\documentclass[runningheads]{llncs}

\usepackage{accv}

\usepackage{accvabbrv}
\usepackage{makecell}
\usepackage{wrapfig}

\usepackage{graphicx}
\usepackage{booktabs}
\usepackage{pdflscape}

\usepackage[accsupp]{axessibility}  %

\usepackage{hyperref}

\usepackage{orcidlink}

\newcommand{\myparagraph}[1]{\smallskip\noindent\textbf{#1.}}

\begin{document}

\title{Group-regularized Adaptive Structured Pruning (\texttt{GASP})}

\author{
Leandro Palma\orcidlink{0009-0008-9526-1196} \and
Kyle Poe\orcidlink{0000-0002-1588-0691} \and
Salma Tarmoun\orcidlink{0009-0004-3461-100X} \and
Lachlan Ewen MacDonald\orcidlink{0000-0003-3601-9777} \and
Benjamin D. Haeffele\orcidlink{0000-0002-7544-7347} \and
Ren\'{e} Vidal\orcidlink{0000-0003-1838-0761}}

\authorrunning{L.~Palma et al.}

\institute{University of Pennsylvania, Philadelphia, USA\\
\email{palmalea@engineering.upenn.edu}
}

\maketitle

\begin{abstract}
  Structured pruning has proven to be an effective technique for reducing the computational cost and memory footprint of deep networks. However, state-of-the-art structured pruning methods often rely on greedy heuristics and require careful tuning of multiple hyperparameters. In contrast, regularization-based methods {promote group sparsity in the network parameters by introducing} sparsity-inducing regularization to the training {objective.} This principled strategy enjoys convergence guarantees; however, it requires a careful design of the {regularizer's} pruning groups and is extremely brittle to the exact value of the regularization strength, drastically limiting its adoption. In this work, we propose \textit{Group-regularized Adaptive Structured Pruning (\texttt{GASP})}, a {principled} pruning method that challenges the supremacy of {costly,} state-of-the-art heuristics by demonstrating that group-sparse regularization achieves {comparable} performance when (1) the pruning groups {are chosen to account for the invariance in the scaling of parameters of }%
  the network architecture and (2) the regularization strength is dynamically adapted to the $\ell_2$ norms of the groups, reducing costly hyperparameter tuning. Moreover, we demonstrate the generality and robustness of \texttt{GASP} across model families, scales, tasks, datasets {and architectures} by pruning well-established pretrained models in both language and vision domains, including reading comprehension on SQuAD, reasoning benchmarks such as PIQA, HellaSwag, WinoGrande, ARC-e, and ARC-c, human pose estimation on COCO, and image classification on ImageNet-1K.
  \keywords{Model compression \and Structured pruning \and Fast inference}
\end{abstract}

\section{Introduction}
\label{sec:intro}

Scaling up model sizes has been a major driver of the success of deep learning in the past decade. For example, transformers, which have become the backbone of state-of-the-art (SOTA) systems in language modeling \cite{devlin2018bert,brown2020language}, computer vision \cite{dosovitskiy2020image}, and beyond, often make more efficient use of the data as the size of the model increases \cite{kaplan2020scaling}. However, scaling up model size inevitably translates into increased compute costs and carbon emissions \cite{cottier2025risingcoststrainingfrontier,10253886}. In response, substantial work has been done in developing model compression techniques that reduce the compute requirements of modern deep learning models. Among such techniques, network pruning, which aims to remove redundant parameters from a model without affecting its generalization ability, has emerged as a highly effective way to reduce the size of pretrained models \cite{papa2024survey}. 

Foundational work in network pruning focuses on \emph{unstructured pruning}, which removes unimportant weights connecting neurons in a model by setting them to zero and updating the rest to compensate for the modification \cite{lecun1989optimal, hassibi1992second}. However, zeroing out isolated weights without any structure does not typically reduce the memory footprint or computational cost unless these weights are organized in structures that hardware devices can leverage. \emph{Structured pruning} addresses this issue by targeting structured groups of parameters within a model that can be set to zero with minimal impact on the model's generalization ability (again, provided that the surviving parameter groups are updated accordingly). 
The structure of the groups is designed to reduce key aspects of the model architecture (e.g., the number of channels in a layer), and after removing these groups, the model has a reduced compute complexity, latency and memory footprint.

State-of-the-art structured pruning methods often use \emph{saliency scores} to rank candidate groups and greedily prune a percentage of the lowest-scoring ones \cite{chen2021chasing, Yang_2023_CVPR, fang2024isomorphic,sengupta2025you}. {Saliency scores estimate} the {performance drop caused by removing a} group {and are} typically obtained from a Taylor approximation of the change in the model output after removing such a group. However, these approximations suffer from cumulative errors due to the dependencies between groups in a multi-layer model and they need to be updated after removing each group. Consequently, these greedy heuristics require {additional data or modules to calculate saliency scores and} costly tuning of multiple hyperparameters determining when to remove the groups, {what} proportion {to remove} of each group {type,} how to update the surviving groups, and {what type} of saliency metric to {use.} 

A simple alternative, grounded in the mature field of sparse representation, is to induce group sparsity with a regularizer, where groups are zeroed out by solving an optimization problem of the form
\begin{equation}\label{eq:composite_objective}
    \min_\mathcal{W} \mathcal{L}(\mathcal{W}) + \lambda\,{ \Omega_\mathcal{G}(\mathcal{W}),}
\end{equation}
where $\mathcal{W} \in \mathbb{R}^n$ is the vector of all model parameters, $\mathcal{L}$ is the training or finetuning loss, $\lambda$ is the amount of regularization imposed, {$\Omega_\mathcal{G}$} is a regularizer inducing group sparsity, {and $\mathcal{G}$ is} the {set of all} groups of {model parameters} to be pruned. An example of a regularizer inducing group sparsity is the mixed $\ell_1/\ell_2$ norm, defined as $\Omega_\mathcal{G}(\mathcal{W}) \triangleq \sum_{g \in \mathcal{G}} \,\|\mathcal{W}_g\|_2,$
where $\mathcal{W}_g$ is a vector containing the parameters in $\mathcal{W}$ indexed by the group $g$.

{ Existing} training algorithms {minimize} \eqref{eq:composite_objective} {using} subgradient-based methods \cite{wen2016learning, liu2017learning, chavan2022vision, fang2023depgraph}. However, since sparsity-inducing regularizers are often non-differentiable (and optimal solutions are typically exactly at non-differentiable locations by construction), this optimization approach often fails in practice and does not produce exactly sparse solutions, requiring a subsequent ad-hoc thresholding step to zero-out groups of parameters \cite{bach2012optimization}. 
In contrast, proximal gradient methods incorporate a proximal operator \cite{moreau1962fonctions} for the non-differentiable regularizer, which yields the parameters update
\begin{align}\label{eq:iterates}
    \mathcal{W}^{t+1} \leftarrow \operatorname{prox}_{\eta {\Omega_\mathcal{G}}}\!\left(\mathcal{W}^t - \eta \nabla \mathcal{L}(\mathcal{W}^t)\right),
\end{align}
where $\eta$ is the learning rate, $\mathcal{W}^t$ are the model parameters at timestep $t$, and the proximal operator is defined as
$\operatorname{prox}_{\eta {\Omega_\mathcal{G}}}(\mathcal{W}) \triangleq \arg\min_{\mathcal{Z}}\left\{ \tfrac{1}{2}\|\mathcal{Z} - \mathcal{W}\|_2^2 + \eta\, {\Omega_\mathcal{G}(\mathcal{Z})} \right\}$.
For many group-sparsity-inducing regularizers of {interest} the proximal operator can be computed efficiently if the groups do not overlap thanks to the separability of the mixed $\ell_1/\ell_2$ penalty. %
Moreover, extensions to proximal gradient methods have also been developed \cite{deleu2023structuredsparsityinducingadaptive} that are compatible with popular optimization algorithms that use diagonal preconditioning, such as Adam \cite{kingma2014adam}.

Despite these viable strategies to optimize \eqref{eq:composite_objective}, regularization-based pruning with proximal operators still faces two main challenges. First, these approaches assume a predefined grouping structure (e.g., attention heads, channels, or neurons) and a corresponding form of the regularizer (e.g., group-lasso), requiring strong prior knowledge about which groups should be pruned. As we show in \cref{subsec:groups} and demonstrate empirically in \cref{subsec:reading} and \cref{subsec:ablations}, current {methods select} groups {that} often {result} in ill-posed regularization, severely affecting the final performance and sparsity of the pruned model. Second, they require expensive tuning of the regularization strength $\lambda$ in \eqref{eq:composite_objective}, as the value of $\lambda$ that delivers a target level of sparsity depends on model size, data, and training dynamics. Furthermore, the performance and sparsity of the model obtained are extremely sensitive to the exact value of $\lambda$ used, as observed by previous works \cite{deleu2023structuredsparsityinducingadaptive,dai2023an} and demonstrated in \cref{subsec:reading}. Together, these issues make regularization-based pruning difficult to tune, {non-robust,} and {inefficient.}

\myparagraph{Paper contributions} To address these challenges we propose \textit{Group-regularized Adaptive Structured Pruning (\texttt{GASP})}, a simple and principled method incorporating two key innovations that make structured pruning more adaptive and effective. Specifically, 
\begin{enumerate}
    \item {\myparagraph{Invariance-aware selection of groups}} \texttt{GASP} jointly {regularizes} rows and biases {of} the first layer together with columns {of} the second layer of the two-layer transformations in {attention, MLP} and {convolution} layers. This coupling accounts for the invariance of such transformations to the scaling of their parameters, outperforming prior approaches that regularize {one} layer. 
    \item {\myparagraph{Adaptive regularization strength}} Given a target sparsity level $s$, \texttt{GASP} introduces an adaptive schedule for the regularization strength based on the $s$-quantile of the distribution of the $\ell_2$ norms of the pruning groups. This automatically adjusts the regularization during training, reducing costly manual tuning while promoting that the desired sparsity {be} achieved. 
    \item {\myparagraph{Robustness}} We demonstrate robustness of \texttt{GASP} by achieving {results comparable with SOTA methods} across both language and vision domains, in diverse model families, sizes, datasets, and tasks. Our experiments include pruning BERT for reading comprehension tasks on SQuAD; Llama2-7B and OPT models from 125M to 6.7B for five reasoning tasks; ViTPose-Base for human pose estimation on COCO; DeiT-Base {and ResNet-34} for image classification on ImageNet-1K.
\end{enumerate}
\section{Related work} 
\label{sec:related_work}

\myparagraph{Saliency score-based structured pruning} Early work in structured pruning removed filters/channels in pretrained CNNs by ranking them according to a saliency score, and greedily dropping the lowest-scoring ones. Common saliency metrics are the $\ell_1$ norm of the groups \cite{DBLP:conf/iclr/0022KDSG17} or a Taylor approximation of the loss w.r.t. the groups' parameters \cite{molchanov2019importance,ding2019global, wang2021neural}. The pruned model is then finetuned to regain the accuracy lost during pruning, possibly alternating between pruning and finetuning for further compression. Modern versions of this approach{ use a controller neural network to calculate the saliency score \cite{sengupta2025you} and} prune several group types in the transformer architecture including neurons in the MLP,{ embedding} dimensions, attention heads, and shared dimensions of the matrices across attention heads in a block{ \cite{Yang_2023_CVPR, fang2024isomorphic, ashkboos2024slicegpt}}. 
Importantly,{ these} methods implement greedy{ heuristics, facing the challenges outlined in \cref{sec:intro}, whereas \texttt{GASP} implements a regularization-based approach. Furthermore, \texttt{GASP} does not prune embedding dimensions across layers, as prior work demonstrated this hurts performance \cite{ma2023llm}. Finally, \texttt{GASP} prunes matrix dimensions within each attention head independently, enabling extra degrees of freedom during compression.}

\myparagraph{Regularization-based structured pruning} 
Early work in regularization-based pruning{, such as SSL \cite{wen2016learning} and DeepHoyer \cite{yang2019deephoyer},} penalize predefined groups in CNNs and MLPs with sparsity-inducing regularizers.{ VACL \cite{gao2019vacl} extends SSL to{ prune embedding} dimensions across layers}. DepGraph \cite{fang2023depgraph}{ further extends SSL} to multiple architectures by automatically detecting groups of dependent parameters.{ In contrast to VACL and DepGraph, \texttt{GASP} keeps the embedding dimensions fixed and instead prunes dimensions within each attention head independently, as explained in the previous paragraph. A related branch of research is Network Slimming (NS){ \cite{liu2017learning}, which prunes} filters/channels of CNNs by applying $\ell_1$ regularization over{ a trainable mask, typically implemented in} the{ scaling parameter} of batch normalization layers. TPP\cite{wang2023trainability}{ extends NS by de-correlating} channels to facilitate{ pruning.} TCP \cite{lee2025tailored}{ changes} NS's $\ell_1$ regularization for adaptive $\ell_p$ regularization.{ ViT-Slim\cite{chavan2022vision} adapts} NS to{ transformers.} Critically, all these works implement subgradient{ methods,} which do not yield sparse{ solutions and require heuristic thresholding, as described in \cref{sec:intro}.} 
}

To address this issue several works propose to use proximal operators \cite{alvarez2016learning, deleu2023structuredsparsityinducingadaptive, chen2021only, dai2023an, wu2024auto}. Alvarez and Salzmann \cite{alvarez2016learning} use the standard proximal operator of the mixed $\ell_1/\ell_2$ to prune groups in CNNs and MLPs. OTO \cite{chen2021only} switches from using sub-gradient methods to{ applying} a{ custom} proximal operator based on{ a} heuristic{ threshold.} AdaHSPG+ \cite{dai2023an} applies the proximal operator in OTO only on subsets of groups determined by a heuristic saliency metric. ATO \cite{wu2024auto} uses a {controller neural network} to determine the extent to which groups are going to be penalized by the proximal operator of OTO.{ Importantly, these} methods{ use non-adaptive} proximal{ operators, which} ignore the information about loss geometry available when training with adaptive optimizers. 
{ ProxSSI} \cite{deleu2023structuredsparsityinducingadaptive}{ solves this issue with} an adaptive proximal operator for the mixed $\ell_1$/$\ell_2${ norm} that uses the information of the loss geometry in the preconditioner of adaptive optimizers such as Adam~\cite{kingma2014adam} to accelerate the optimization. We employ this proximal operator due to its fast convergence and its simplicity, avoiding the need to tune additional hyperparameters.{ However,} all these works penalize groups ignoring the invariance of multiple transformations in transformers, as explained in \cref{subsec:groups}. Moreover, these regularization-based methods are extremely brittle to the value of the regularization strength chosen \cite{dai2023an, deleu2023structuredsparsityinducingadaptive}, drastically limiting their adoption as is demonstrated in \cref{subsec:reading}.{ In contrast, \texttt{GASP} selects pruning groups accounting for the invariance of the scaling of their parameters and adaptively adjusts the regularization strength, minimizing hyperparameter tuning cost.}

\section{Our method: \texttt{GASP}}\label{sec:methodology}
For a given training or finetuning loss $\mathcal{L}$, \texttt{GASP} minimizes \eqref{eq:composite_objective} using a proximal gradient method with the adaptive proximal operator of the mixed $\ell_1/\ell_2$ norm \cite{deleu2023structuredsparsityinducingadaptive}. For the remainder of the paper, we assume that we are given a pretrained model, $\mathcal{W}^{(0)}$, but we emphasize that \texttt{GASP} is agnostic to whether we are training from scratch or from a specific initialization. 

\subsection{Selection of pruning groups}\label{subsec:groups}
A critical step of structured pruning methods is to determine the pruning groups. {As discussed in \cref{sec:intro}, repeatedly applying the proximal operator in \eqref{eq:iterates} sets the $\ell_2$ norm of some of the groups to zero, in which case these groups may be removed from the model without changing its output or affecting its capabilities.} %
Therefore, {we propose to choose} the {groups such that,} once the regularization drives the parameters of {a} group to zero, the output of the model {does} not change. This requires {taking into} account the invariance of the model with respect to the parameters. Concretely, multiple two-layer transformations in the transformer architecture take the form
\begin{equation}\label{eq:two_layer_transformation}
    Y = f(W_1, W_2;X) = W_2\phi(W_1 \, X) = \sum_{i=1}^h W_2[:, i] \phi(W_1[i, :] \,X)
\end{equation}
where $X$ is a matrix input to the transformation, $Y$ is the output, $\phi$ is a coordinate-wise activation function, $W_1$ and $W_2$ are the weight matrices in the first and second layers\footnote{We omitted the biases in \eqref{eq:two_layer_transformation} for clarity, but these can be easily accounted for. 
}, $W[i, :]$ indicates the $i$-th row of $W$ and $W[:, i]$ indicates the $i$-th column of $W$. {Note from \eqref{eq:two_layer_transformation} that in the case of fully connected} layers, $Y$ naturally decomposes as a sum over non-overlapping groups of {parameters. Similar} decompositions occur in other common operators like convolutions, which decompose as sums over convolutions of slices of the convolutional kernel {parameters.} As a result, it is necessary to penalize the entire group of parameters for the pruning regularization to be well posed. {To see this} consider the common case where $\phi$ is the identity or positively homogeneous {(e.g., the identity or ReLU function).} Then, these transformations are invariant with respect to scaling the rows $W_1[i, :]$ and the columns $W_2[:, i]$.  I.e., by simply scaling down the parameters of $W_1[i,:]$ we can reduce the norm of the row while appropriately increasing the norm/scale of $W_2[:, i]$, and the output of the transformation stays the same. {Therefore,} regularization schemes that only penalize the norm of the rows $W_1[i, :]$, such as \cite{alvarez2016learning,deleu2023structuredsparsityinducingadaptive,chen2021only, dai2023an, wu2024auto}, can be made arbitrarily small while the overall function of the network operator remains constant by increasing the norm/scale of $W_2[:, i]$. Likewise, many other commonly used non-linearities (SwiGLU, GeLU, etc.) closely mimic the behavior of the ReLU function and have similar pathologies. {While the discussion so far has been specifically for two fully-connected layers, the same analysis holds for three key architectural modules of transformers:} 
\begin{enumerate}%
    \item {\label{item:mlp}MLP} layers, $f_{MLP}(W_{up}, W_{down};X) = W_{down}\phi(W_{up} \, X)$, {where} $W_1$ corresponds to the $W_{up}$ projection and $W_2$ corresponds to the $W_{down}$ projection.
    \item {\label{item:qk_dimension}The} input to the softmax function in attention layers, $f_{QK}(W_Q, W_K;X) = W_Q^\top W_KX$, {where} $W_1$ corresponds to $W_K$ and $W_2$ corresponds to $W_Q^\top$.
    \item {\label{item:vout_dimension}The} output of each attention head {with scores $A$}, $f_{OV}(W_V, W_O;XA) = W_OW_VXA$, {where} $W_1$ corresponds to $W_V$ and $W_2$ corresponds to $W_O$. 
\end{enumerate}

To solve {the ill-posed regularization} we propose to penalize groups of parameters that decompose as {the} summation {\eqref{eq:two_layer_transformation}} in all blocks of the transformer architecture, which more naturally penalizes the structure of the network architecture and results in a well-posed regularizer.
{ Concretely, \texttt{GASP} selects as pruning groups the parameters} in {each term} of the {summation corresponding to the modules \ref{item:mlp}, \ref{item:qk_dimension}} and {\ref{item:vout_dimension}. Sparsity is induced over these groups} by utilizing the following regularization terms in the objective \eqref{eq:composite_objective} for every transformer block $l$:
\begin{align}\label{eq:regularizers}
    \Omega_{MLP}(\mathcal{W}_l) &= \sum_{i=1}^{d_{ff}}\sqrt{{ \|W^l_{down}[:,i]\|_2^2} + {\|W^l_{up}[i,:]\|_2^2} }\\
    \Omega_{QK}(\mathcal{W}_l) &= \sum_{i=1}^{d_k\cdot h}\sqrt{{ \|W^l_{Q}[i,:]\|_2^2} + {\|W^l_{K}[i,:]\|_2^2}} \\
    \Omega_{OV}(\mathcal{W}_l) &= \sum_{i=1}^{d_v\cdot h}\sqrt{{ \|W^l_{O}[:,i]\|_2^2} + {\|W^l_{V}[i,:]\|_2^2}}
\end{align}
where $\mathcal{W}_l$ are the parameters of the $l$-th transformer block.  Following the notation in \cite{vaswani2017attention}, $d_{ff}$ is the number of units in the MLPs, $d_k$ is the number of rows in the {$W^l_Q$} and {$W^l_K$} matrices (recall that {$W_Q^{l\top}$} is the matrix whose columns we should penalize as described above), $d_v$ is the number of rows in the {$W^l_V$} matrix, and $h$ is the number of heads in each transformer block. {Given this choice of regularization, for a transformer with $L$ blocks,} %
{ \texttt{GASP} aims to solve:}
\begin{equation}\label{eq:final_objective}
    {\min_\mathcal{W} \mathcal{L}(\mathcal{W}) +  \lambda^t\sum_{l=1}^{L} \Big( \Omega_{MLP}(\mathcal{W}_l) + \Omega_{QK}(\mathcal{W}_l) + \Omega_{OV}(\mathcal{W}_l) \Big),}
\end{equation}
{ where $\lambda^t$ is the regularization strength at optimization step $t$.} In \cref{subsec:reading} we demonstrate that the selection of groups in \texttt{GASP} strongly outperforms that of competitor regularization-based structured pruning methods {\cite{deleu2023structuredsparsityinducingadaptive,chen2021only, dai2023an}.} Furthermore, in \cref{subsec:ablations} we conduct rigorous ablation studies {that} compare pruning the groups {we propose} against pruning only rows and biases in the first layer, finding that our selection of groups is superior to only penalizing the first layer.

\subsection{Adaptively setting the regularization strength}\label{subsec:lambda}

\begin{figure}
  \vspace{-3mm}
  \centering
  \begin{subfigure}{0.49\linewidth}
    {\includegraphics[width=.98\linewidth]{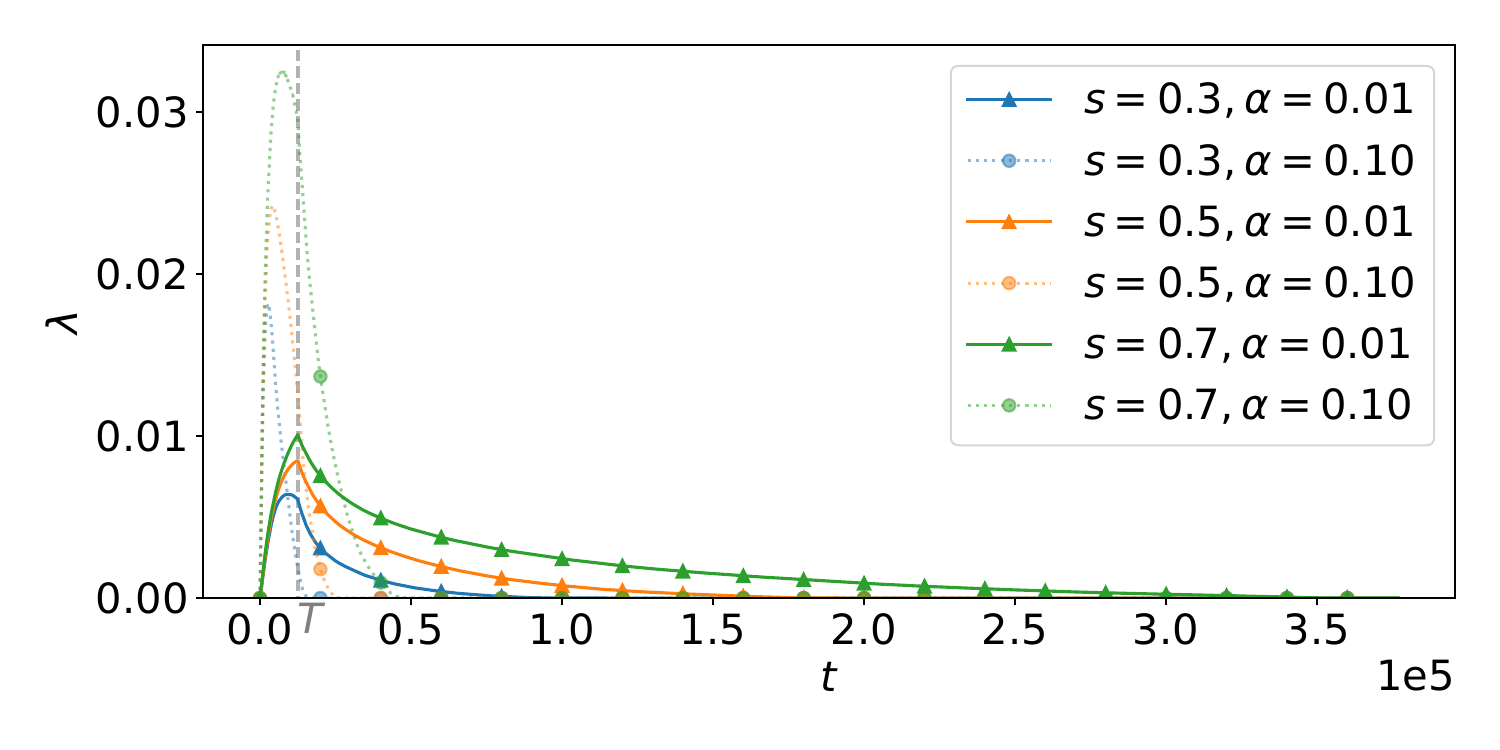}}
    \label{fig:sparsity}
  \end{subfigure}
  \hfill
  \begin{subfigure}{0.49\linewidth}
    {\includegraphics[width=.98\linewidth]{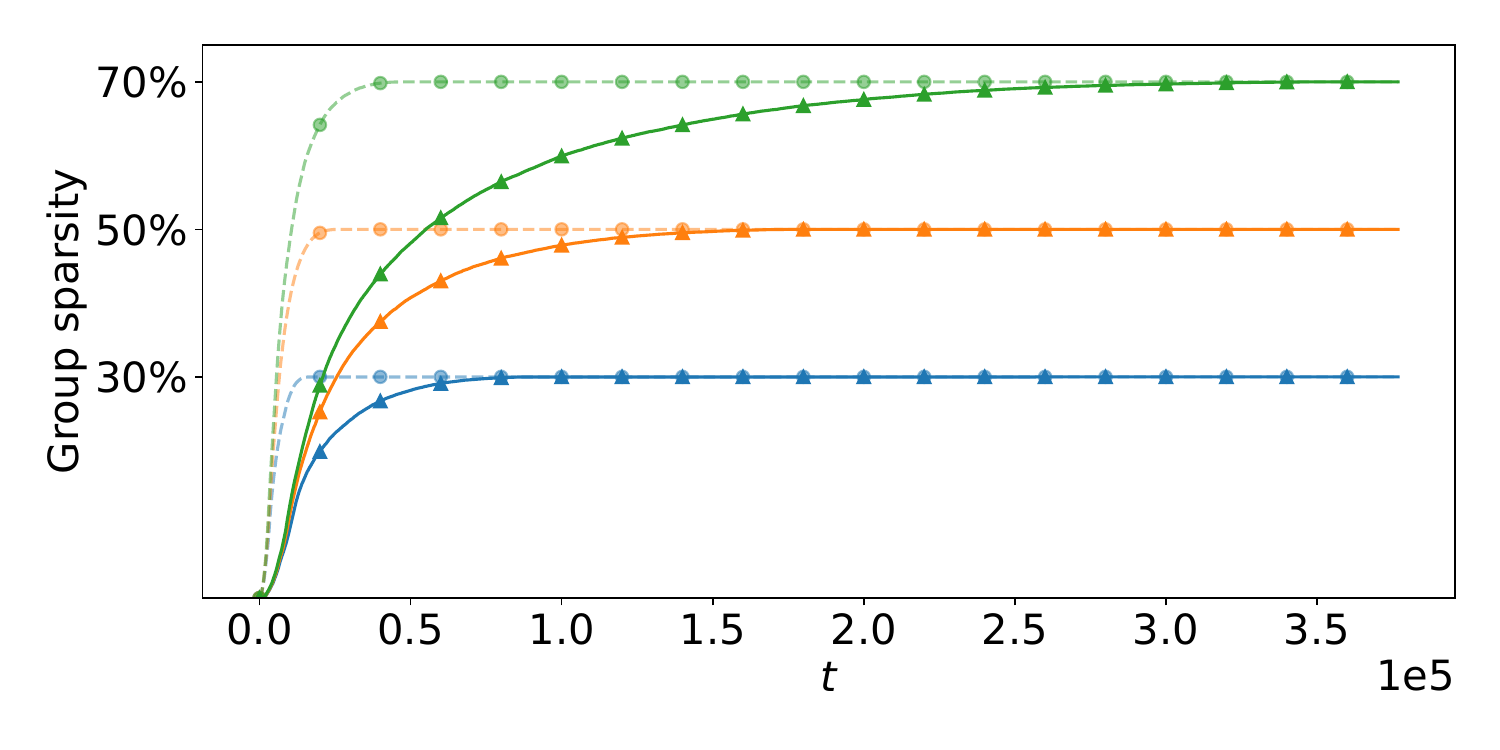}}
  \end{subfigure}
  \caption{Group sparsity achieved and regularization strength ($\lambda$) imposed by \eqref{eq:lambda} as a function of the optimization step ($t$) for a subset of the ablations in \cref{subsec:ablations}. Our $\lambda$-schedule starts from $\lambda = 0$ and increases until it peaks at or before $t=T$, driven by the linearly increasing term $\min\left\{\frac{t}{T}, 1\right\}$ which peaks at $t=T$. As $\lambda$ increases, the $s$-quantile of the $\ell_2$ norm  {decreases because} of \eqref{eq:iterates}, causing $\lambda$ to peak. Once $q_s = 0$, $\lambda$ is set to zero and the model is not further penalized for the remainder of the optimization.}
    \label{fig:lambda_fig}
    \vspace{-8mm}
\end{figure}

As discussed in \cref{sec:intro}, regularization-based pruning requires expensive tuning of the regularization strength, $\lambda$ in \eqref{eq:composite_objective}, to achieve a desired level of sparsity. 
\begin{wrapfigure}{r}{.5\textwidth}
\vspace{-5mm}
\includegraphics[width=.5\textwidth]{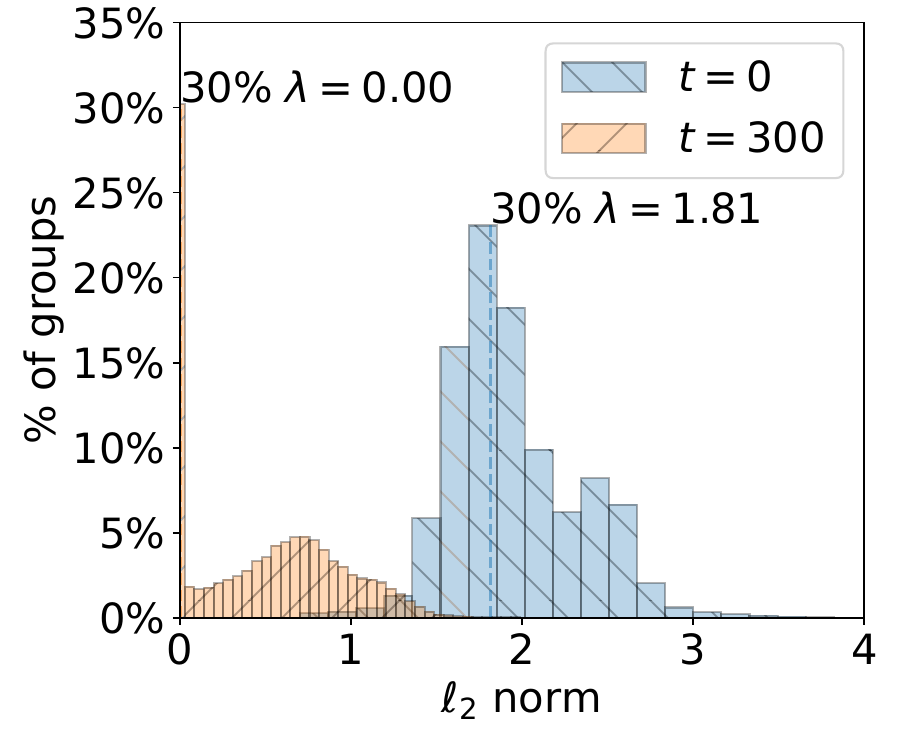}
\caption{Histogram of the $\ell_2$ norm of {all pruning} groups at different epochs in the finetuning of DeiT-Base with the schedule described in \cref{subsec:lambda}.}
   \label{fig:hist}
\vspace{-5mm}
\end{wrapfigure} 
To solve this issue we propose a novel schedule for $\lambda$. Specifically, given a target sparsity percentage $s\in[0,1]$, {at optimization step $t$} we set {$\lambda^t$} proportional to the {$s$-quantile, $q_s$,} of the distribution of the $\ell_2$ norms of all pruning groups (including groups already zeroed {out).} Following prior work \cite{chen2021only,dai2023an,wu2024auto}, we also allow for a warm-up phase in which we stabilize the optimization by gradually increasing the regularization from zero to the scaled $s$-quantile mentioned before. This increase is linear in the number of optimization steps until a predefined step $T$ is reached. In summary, our adaptive schedule for the regularization strength is
\begin{equation}\label{eq:lambda}
            {\lambda^t} = \alpha\,q_s(\mathcal{W}^{t})\,\min\left\{\frac{t}{T}, 1\right\},
\end{equation}
where $\alpha > 0$ is a hyperparameter. At first, one might question whether much has been gained, as we have replaced selecting one hyperparameter ($\lambda$) with two $(\alpha, T)$, but as we show later (\cref{subsec:ablations}) these hyperparameters are significantly easier to select than tuning {$\lambda$,} and model performance is very stable w.r.t. the choice of these parameters. To observe the intuition behind our approach,  note that {when starting from a dense model} the target sparsity $s$ is achieved when $q_s$ is zero, as at this point $s$\% of groups are zero. \cref{fig:hist} shows the distribution of the $\ell_2$ norms of the groups defined in \cref{subsec:groups}, the corresponding $q_s$ and $\lambda$ at different epochs ($t \in \{0,300\}$) during the finetuning of a pretrained model. From this observation, our $\lambda$-schedule is analogous to an augmented Lagrangian method to enforce the constraint $q_s=0$, where the strength of the ``Lagrange multiplier'', $\lambda$, is increased/decreased proportionally to how much the constraint is violated. Concretely, if $q_s$ is larger than zero the regularization strength is set proportional to its magnitude to drive it to zero; if $q_s$ is already zero, the regularization strength is decreased to zero as the constraint is already satisfied. Fig. \ref{fig:lambda_fig} shows the regularization strength set by \eqref{eq:lambda} for %
different values of the target sparsity ($s$), which is consistently achieved {by \texttt{GASP} despite an order of magnitude change in the scaling hyperparameter $\alpha$.} %

In \cref{subsec:ablations} we conduct ablation studies to show the robustness of \texttt{GASP} to changing the value of the hyperparameters $\alpha$ and $T$. We find that \texttt{GASP} consistently delivers the required sparsity ($s$) with the same performance across several orders of magnitude of both hyperparameters; this is in stark contrast to prior methods, which require delicate tuning of the brittle regularization \cite{chen2021only, deleu2023structuredsparsityinducingadaptive, dai2023an, wu2024auto}.

\begin{remark}[Computational analysis]
\texttt{GASP} does not increase the computation complexity or memory requirements {relative to} training using standard optimizers like Adam. The base implementation of the adaptive proximal operator of the mixed $\ell_1/\ell_2$ norm   \cite[Algorithm 2]{deleu2023structuredsparsityinducingadaptive} does not require extra memory and its complexity {$\mathcal{O}(n)$} is linear in the number {$n$} of parameters. Our $\lambda$-schedule only requires storing the $\ell_2$ norms of all $k$ pruning groups in the model, with $k$$\ll$$n$ (for example, for Llama2-7B, $k$=4M). The $\ell_2$ norm of all groups is calculated at each step of the optimization by the proximal operator; no additional computation is required to obtain the $s$-quantile, beyond sorting the $\ell_2$ norms of the groups, which has complexity $\mathcal{O}(k \log k)$. This efficiency in the computation of $q_s$  allows \texttt{GASP} to dynamically adapt the regularization after every optimization step. 

\end{remark}
\section{Experiments}\label{sec:experiments}
We demonstrate the generality {and competitive performance} of \texttt{GASP}  by pruning well-established pretrained models for a diverse set of tasks comprising reading comprehension on SQuAD; commonsense reasoning on PIQA, HellaSwag, WinoGrande, ARC-e, and ARC-c; human pose estimation on COCO; and image classification on ImageNet-1K. We include ablation studies to demonstrate the effectiveness of the design choices in \cref{sec:methodology}. In all experiments we finetune a pretrained model by minimizing \eqref{eq:final_objective} and evaluate the compressed model's performance on the given tasks. {In this section we focus on evaluations on transformers and defer the evaluation on ConvNets to \cref{sec:conv_nets}, where we demonstrate that \texttt{GASP} generalizes to other architectures, achieving performance comparable with SOTA methods when pruning ResNet34 for image classification on ImageNet-1K. Similarly, here we focus on measuring $\text{FLOPs speedup}:=\frac{\text{base FLOPs}}{\text{pruned FLOPs}}$, as this widely-adopted metric allows for fair comparison across different hardware. We present absolute FLOPs and throughput measurements in \cref{sec:throughput}. Finally, we indicate with ``$*$'' works that do not report group sparsity.}

\subsection{Reading comprehension}\label{subsec:reading} 

\myparagraph{Implementation details} We begin by demonstrating the superiority of our selection of groups and adaptive regularization strength in the same experimental setting as competitor structured pruning methods using proximal operators \cite{deleu2023structuredsparsityinducingadaptive, chen2021only, dai2023an}, namely pruning BERT \cite{devlin2018bert} for reading comprehension on the SQuADv1.1 \cite{rajpurkar2016squad100000questionsmachine} dataset. Specifically, we finetune \texttt{bert-base-uncased} using Adam for 10 epochs with initial learning rate $3\times10^{-5}$ with other parameters set to their default values in Huggingface's Transformers library \cite{wolf2020huggingfacestransformersstateoftheartnatural}.

\begin{wraptable}{r}{.67\textwidth}
\vspace{-12mm}
  \caption{Experiment pruning BERT on SQuADv1.1.}
  \label{tab:bert}
  \centering
  \begin{tabular}{@{} l c c c c@{}} 
    \toprule
    Method  & \makecell{Group\\ sparsity} & \makecell{FLOPs\\speedup}  & \makecell{Exact \\match}  & \makecell{F1}\\
    \midrule
    BERT  & 0\% & 1.00$\times$  & 81.0\%  & 88.3\% \\
    \midrule
    ProxSSI \cite{deleu2023structuredsparsityinducingadaptive}  & 16.6\% & 1.20$\times$ & 72.3\% & 82.0\% \\
    OTO \cite{chen2021only} & 10.0\% & 1.11$\times$ &75.0\% & 84.1\% \\
    OTO & 23.8\% & 1.31$\times$ & 72.3\% & 82.1\% \\
    AdaHSPG+\cite{dai2023an} & 10.0\% & 1.11$\times$ & 75.2\% & 84.3\% \\
    AdaHSPG+ & 30.0\% & 1.41$\times$ &72.6\% & 82.5\% \\
    \midrule
    \texttt{GASP}$'$ ($\lambda$=$1$$\times$$10^{-5}$) & {4.6\%} &  1.05$\times$ &78.6\% & 87.2\% \\
    \texttt{GASP}$'$ ($\lambda$=$5$$\times$$10^{-5}$) & {37.5\%} & 1.60$\times$ & 75.1\% & 84.7\% \\
    \texttt{GASP}$'$ ($\lambda$=$1$$\times$$10^{-4}$) & {76.8\%} & 3.96$\times$ & 68.8\% & 79.7\% \\
    \midrule
    \texttt{GASP} ($s=0.1$) & {10.0\%} &  1.11$\times$ & 78.0\% & 86.7\% \\
    \texttt{GASP} ($s=0.2$) & {20.0\%} &  1.24$\times$ & 77.0\% & 85.9\% \\
    \texttt{GASP} ($s=0.3$) & \textbf{30.0\%} & \textbf{1.41$\times$} & \textbf{75.6\%} & \textbf{85.1\%} \\
    \bottomrule
  \end{tabular}
  \vspace{-5mm}
\end{wraptable}
\myparagraph{Comparison with competitor methods using proximal operators}
\cref{tab:bert} compares the performance of ProxSSI \cite{deleu2023structuredsparsityinducingadaptive}, OTO \cite{chen2021only}, AdaHSPG+ \cite{dai2023an}, and \texttt{GASP} with constant regularization (indicated as \texttt{GASP}$'$) and with the adaptive regularization proposed in \cref{subsec:lambda} ($\alpha=0.001$, $T=5$ epochs). First, note that \texttt{GASP} with constant regularization strength is the same as ProxSSI \cite{deleu2023structuredsparsityinducingadaptive}, the only difference being our definition of groups in \cref{subsec:groups}. Nevertheless, {\texttt{GASP} achieves higher sparsity levels (20\% and 30\% vs 16.6\% of ProxSSI) with higher performance (85.9\% and 85.1\% F1 vs 82.0\% of ProxSSI),} demonstrating the superiority of our selection of groups. Second, we observe that enforcing group sparsity with a constant value of regularization strength is extremely sensitive to the exact value of $\lambda$ in \eqref{eq:composite_objective}, drastically changing the resulting model performance and sparsity with small changes (of the order $10^{-5}$) of the value of $\lambda$. This brittleness translates into extended, costly hyperparameter tuning to find the exact value of regularization strength that delivers the desired level of sparsity \cite{dai2023an}, motivating our development of the adaptive regularization in \cref{subsec:lambda}. Third, \texttt{GASP} with adaptive regularization outperforms {competitor methods by delivering higher or the same sparsity (30\% vs 23.8\% of OTO and 30\% of AdaHSPG+) with higher  performance (85.1\% F1 vs 82.1\% of OTO and 82.5\% of AdaHSPG+).}

\subsection{Commonsense reasoning}\label{subsec:language} 

\begin{wraptable}{r}{.56\textwidth}
\vspace{-12mm}
  \caption{Experiment pruning Llama2-7B. We report the avg. zero-shot accuracy over 5 tasks.}
  \label{tab:llama}
  \centering
  \begin{tabular}{@{} l c c c c@{}} 
    \toprule
    Method & \makecell{Group\\ sparsity} & \makecell{FLOPs\\speedup} & \makecell{Avg. Zero-\\shot acc.} \\
    \midrule
    Llama2-7B & 0\% & 1.00$\times$ & 69.0\% \\
    \midrule
    SliceGPT \cite{ashkboos2024slicegpt} & 9.4\% & 1.10$\times$ & 58.2\% \\
    PruneNet \cite{sengupta2025you} & 12.0\% & 1.15$\times$ & 61.7\% \\
    \texttt{GASP} ($s=0.5$) &  \textbf{19.2\%} & \textbf{1.19$\times$} & \textbf{65.3\%} \\
    \midrule
    SliceGPT & 15.3\% & 1.18$\times$ & 55.5\% \\
    PruneNet & 16.0\% & 1.20$\times$ & 58.6\% \\
    \texttt{GASP} ($s=0.7$) & \textbf{20.6\%} & \textbf{1.21$\times$} & \textbf{64.9\%} \\
    \midrule
    SliceGPT & 21.4\% & \textbf{1.27$\times$} & 51.5\% \\
    PruneNet & 19.0\% & 1.24$\times$ & 55.5\% \\
    \texttt{GASP} ($s=0.9$) & \textbf{22.0\%} & 1.23$\times$ & \textbf{64.2\%} \\
    \bottomrule
  \end{tabular}
  \vspace{-5mm}
\end{wraptable}
\textbf{Implementation details.}  We demonstrate the generality and efficacy of \texttt{GASP} by pruning well-established large language models (LLMs) for language generation and evaluating them on standard commonsense reasoning tasks. Specifically, we prune Llama2-7B \cite{touvron2023llama} and the OPT models \cite{zhang2022opt}, ranging from 125M to 6.7B parameters, on the C4 dataset \cite{raffel2020exploring}. The finetuning objective is the cross-entropy loss between the predicted next token and the ground-truth next token in the sequence. We use the AdamW \cite{loshchilov2017decoupled} optimizer with a fixed learning rate of $2 \times 10^{-6}$, a batch size of $32$, and optimize for $1000$ steps (mini-batches), while keeping other settings at their default PyTorch values. {In all our experiments, we} set the {$\alpha$ hyperparameter} of \texttt{GASP} to $\alpha = 0.01$. For Llama2 we set $T = 200$ and for OPT models we set $T = 100$ steps. For Llama2, we penalize only groups 1 and 3 as defined in \cref{subsec:groups}. Following \cite{ashkboos2024slicegpt, sengupta2025you}, we report the average zero-shot accuracy of all models on five commonsense reasoning benchmarks: PIQA \cite{bisk2020piqa}, HellaSwag \cite{zellers2019hellaswag}, WinoGrande \cite{sakaguchi2021winogrande}, ARC-e, and ARC-c \cite{clark2018think}.

\myparagraph{Comparison with SOTA methods} \cref{tab:llama} compares the performance of Llama2-7B compressed with \texttt{GASP} for target sparsities 0.5, 0.7, and 0.9,  against the uncompressed model and SOTA structured pruning methods for LLMs. \texttt{GASP} {achieves} higher sparsity {(22\% vs 21.4\% of SliceGPT and 19\% of PruneNet) and} higher {performance (64.2\% vs 51.5\% of SliceGPT} and {55.5\% of PruneNet),} with only a 4.8\% drop in {accuracy relative to the uncompressed model.} {Note that \texttt{GASP} did not achieve the target sparsity, which we attribute to the small number of optimization steps. Nevertheless,} these results show that \texttt{GASP} is competitive with SOTA methods in the language domain.

\begin{table}
  \caption{Experiment pruning OPT models of sizes 125M to 6.7B on 4 different datasets: C4, Wikitext2, Alpaca and Penn Treebank. We report the average zero-shot accuracy over 5 reasoning tasks. We fixed the target sparsity to $s=0.1$.}
  \label{tab:opt}
  \centering
  \begin{tabular}{@{} l c c c c@{}} 
    \toprule
    Model & Dataset & \makecell{Group\\ sparsity} & \makecell{FLOPs\\speedup} & \makecell{Avg. Zero-\\shot acc.} \\
    \midrule
    OPT-125m & - & 0\% & 1.00$\times$ & 41.0\% \\
    \texttt{GASP} & C4 & 4.3\% & 1.03$\times$ & 41.3\% \\
    \midrule
    OPT-1.3B & - & 0\% & 1.00$\times$ & 50.6\% \\
    \texttt{GASP} & C4 & 7.1\% & 1.07$\times$ & 52.5\% \\
    \midrule
    OPT-2.7B & - & 0\% & 1.00$\times$ & 53.5\% \\
    \texttt{GASP} & C4 & 7.9\% & 1.08$\times$ & 56.1\% \\
    \midrule
    OPT-6.7B & - & 0\% & 1.00$\times$ & 57.7\% \\
    \texttt{GASP}& C4 & 7.2\% & 1.08$\times$ & 58.0\% \\
    \texttt{GASP}& Wikitext-2 & 6.2\% & 1.06$\times$ & 60.3\% \\
    \texttt{GASP}& Alpaca & 7.5\% & 1.08$\times$ & 59.2\% \\
    \texttt{GASP}& Penn Treebank & 6.5\% & 1.07$\times$ & 56.5\% \\
    \bottomrule
  \end{tabular}
\end{table}

\myparagraph{Compression across model sizes and datasets} \cref{tab:opt} evaluates the performance of \texttt{GASP} for a fixed target sparsity $s=0.1$ when changing the size of the base model, and changing the finetuning dataset across widely different datasets. Since existing methods did not report FLOPs speedup or group sparsity achieved in the OPT family, we compare only against the uncompressed models. Our method is able to deliver consistent speedups for most of the models, achieving a lower sparsity only on the smallest OPT model, which is arguably the harder to prune. In all cases the accuracy compared to the baseline is not only retained but also improved. Furthermore, we demonstrate that \texttt{GASP} achieves consistent group sparsity levels across very different datasets. Specifically, we report the performance of \texttt{GASP} when pruning OPT-6.7B on four different datasets: C4, Wikitext-2 \cite{merity2016pointer}, Alpaca \cite{alpaca}, and Penn Treebank \cite{marcus1993building}. These datasets vary widely in domain: C4 consists of general English web text, Wikitext-2 contains curated Wikipedia articles, Alpaca is an instruction-tuning corpus, and Penn Treebank comprises newswire text. Note that {final} accuracy varies across datasets, which is expected since each dataset aligns differently with the tasks used for evaluation. {As with Llama2, target sparsity is not achieved, arguably due to the small number of optimization steps. Nevertheless, \texttt{GASP}} delivers sparsity within 1.3\% variation across datasets, demonstrating robustness to the choice of dataset.

\subsection{Human pose estimation}\label{subsec:pose_estimation}

Human pose estimation (HPE) is an {important} task in computer vision where the goal is to estimate the location of the joints of one or more humans in an image. Notably, it is an application that requires low latency and compute resources as HPE is frequently used in real-time applications on edge devices \cite{10.1145/3603618}. Transformers have achieved superior performance in HPE \cite{xu2022vitpose}, but their high compute and memory requirements have limited their adoption \cite{lee2024vision}. Recent pruning methods for HPE \cite{ma2022ppt, kinfu2023efficient, kinfu2025transformers} (and the references therein) have leveraged token sparsification \cite{rao2021dynamicvit}, token fusion \cite{liang2022not}, token pruning \cite{liu2022adaptive}, or token selection \cite{chen2021chasing} to improve computational efficiency. More specifically, these approaches rank tokens within each transformer block using attention scores and then drop or aggregate a percentage of the lowest-ranked tokens. However, to the best of our knowledge, no prior work has explored structured pruning of transformer parameters to enhance the efficiency of HPE models. Moreover, recent advances in image classification advocate for jointly sparsifying both parameter groups and tokens \cite{li2025prance}, suggesting that similar strategies could benefit HPE as well.

\begin{wraptable}{r}{.58\textwidth}
\vspace{-12mm}
  \caption{Experiment pruning ViTPose-Base on COCO for human pose estimation. $*$ not reported. }
  \label{tab:coco}
  \centering
  \begin{tabular}{@{} l c c c c@{}} 
    \toprule
    Method & \makecell{Group\\ sparsity} & \makecell{FLOPs\\speedup} & \makecell{AP} \\
    \midrule
    ViTPose-Base & 0\% & 1.00$\times$ & 75.7\% \\
    \midrule
    EViTP-B/JT \cite{kinfu2023efficient} & $*$ & 1.31$\times$ & 76.5\% \\
    TokenP-L/D24 \cite{li2021tokenpose} & $*$ & 1.64$\times$ & 75.1\% \\
    HRFormer-B \cite{yuan2021hrformer} & $*$ & 1.62$\times$ & 75.6\% \\
    \midrule
    \texttt{GASP} ($s=0.1$) & 10.0\% & 1.08$\times$ & 75.2\% \\
    \texttt{GASP} ($s=0.2$) & 20.0\% & 1.20$\times$ & 75.0\% \\
    \texttt{GASP} ($s=0.3$) & 30.0\% & 1.35$\times$ & 74.8\%\\
    \bottomrule
  \end{tabular}
  \vspace{-5mm}
\end{wraptable}
\myparagraph{Implementation details}
We evaluate the performance of \texttt{GASP} by pruning the well-established pretrained ViTPose-Base \cite{xu2022vitpose} on the COCO dataset \cite{lin2014microsoft}, a challenging benchmark for multi-person 2D pose estimation. The COCO dataset comprises 57K training and 5K validation images, each one with up to 17 joints annotated per human. The finetuning loss we use is the mean squared error between the ground-truth heatmap of a joint and the predicted heatmap for that joint. The optimizer we use is AdamW \cite{loshchilov2017decoupled} with a learning rate of $5\times10^{-4}$, batch size of $512$, weight decay of $0.1$, and we optimize for $210$ epochs with a learning rate decay of 10 at the 170th and 200th epochs. Other parameters are set according to \cite{xu2022vitpose}. For \texttt{GASP} we choose $\alpha=10^{-5}$ and $T=1000$ optimization steps. 

\myparagraph{Comparison with SOTA methods} \cref{tab:coco} compares the performance of the model compressed by \texttt{GASP} against the uncompressed model as well as models compressed by SOTA methods that apply the token selection approach. For all methods we report the standard average precision (AP) as the performance evaluation metric. All models compared use the standard resolution of $256 \times 192$ pixels. Our method is able to compress ViTPose-Base and achieve a $1.35\times$ speedup in FLOPs with a drop in AP of {0.9\% with respect to the uncompressed model and 1.7\% with respect to SOTA pruning methods} that rely on architectures specialized to HPE and leverage a task-specific token selection procedure. Furthermore, in the case of EViTP-B/JT \cite{kinfu2023efficient} the training data comprises 5 different HPE datasets, with COCO being only one of them. In conclusion, with a simple and general method based on group-sparsity-inducing regularization we achieve performance {comparable to} specialized methods that leverage domain-specific architectures and training.

\subsection{Image classification}\label{subsec:image_classification}

\myparagraph{Implementation details}
We evaluate the performance of \texttt{GASP} pruning the pretrained DeiT-Base \cite{touvron2021training} on ImageNet-1K dataset \cite{ILSVRC15}. We train with distillation from a CNN model using the same loss as \cite{Yang_2023_CVPR} for $300$ epochs. We use AdamW with fixed learning rate of $2\times10^{-4}$ and batch size of $1024$, and other hyperparameters set as in \cite{Yang_2023_CVPR}. \texttt{GASP} parameters are $\alpha=0.01$ and $T=10$ epochs.

\begin{wraptable}{r}{.53\textwidth}
\vspace{-12mm}
  \caption{Experiment pruning DeiT-Base with distillation on ImageNet-1K. $*$ not reported.}
  \label{tab:imagenet}
  \centering
  \begin{tabular}{@{} l c c c c@{}} 
    \toprule
    Method & \makecell{Group\\ sparsity} & \makecell{FLOPs\\speedup} & \makecell{Top-1 \\acc.} \\
    \midrule
    DeiT-Base & 0\% & 1.00$\times$ & 83.3\% \\
    \midrule
    NViT \cite{Yang_2023_CVPR} & $*$ & 2.57$\times$ & 83.3\% \\
    S$^2$ViTE-B-40 \cite{chen2021chasing} & $*$ & 1.34$\times$ & 82.9\% \\
    AutoFormer-B \cite{chen2021autoformer} & $*$ & 1.33$\times$ & 82.9\% \\
    ViT-Slim-B \cite{chavan2022vision} & 40.0\% & 1.65$\times$ & 82.4\%\\
    \midrule
    \texttt{GASP} ($s=0.3$) & 30.0\% & 1.43$\times$ & 81.6\% \\
    \texttt{GASP} ($s=0.5$) & 50.0\% & 2.00$\times$ & 80.5\% \\
    \texttt{GASP} ($s=0.7$) & 70.0\% & 3.29$\times$ & 76.8\% \\
    \bottomrule
  \end{tabular}
  \vspace{-5mm}
\end{wraptable}
\myparagraph{Comparison with SOTA methods}\label{textbf:distillation}
\cref{tab:imagenet} compares the results obtained with \texttt{GASP} against the uncompressed model and SOTA methods \cite{Yang_2023_CVPR,chen2021chasing,chen2021autoformer, chavan2022vision}. {\texttt{GASP}} is able to deliver the exact sparsity we target, providing comparable speedups to SOTA methods at the cost of a drop from 1.7\% to 6.5\% in Top-1 accuracy {relative} to the uncompressed model. {This demonstrates} that {\texttt{GASP} maintains robust performance in image classification without costly hyperparameter tuning.}

\subsection{Ablations}\label{subsec:ablations}

We study the robustness of \texttt{GASP} to varying the value of the hyperparameters $\alpha$ and $T$, as well as the impact on the performance of changing the group selection proposed in \cref{subsec:groups}. As in \cref{subsec:image_classification}, we prune DeiT-Base on ImageNet-1K for $300$ epochs with the difference that the finetuning loss is the cross-entropy without distillation. The optimizer we use is AdamW with a fixed learning rate of $2\times10^{-6}$, batch size of $1024$, weight decay of $10^{-4}$. Other settings are left to their default values in PyTorch \cite{Ansel_PyTorch_2_Faster_2024}. We verify the efficacy of the groups proposed in \cref{subsec:groups}, by comparing them to an alternative grouping that includes only the rows and biases of the first layer for $\Omega_{MLP}$ and $\Omega_{QK}$. Specifically, we compare the performance of models compressed by optimizing \eqref{eq:final_objective}, which incorporates the groups defined in \cref{subsec:groups}, and the performance of the models compressed by optimizing the following
\begin{align}\label{eq:first_layer_objective}
    \min_\mathcal{W} \mathcal{L}&(\mathcal{W}) + \lambda^t\sum_{l=1}^{L} \Big( \Omega_{up}(\mathcal{W}_l) + \Omega_{Q}(\mathcal{W}_l) + \Omega_{OV}(\mathcal{W}_l) \Big)
\end{align}
where $\Omega_{up}(\mathcal{W}_l) \triangleq \sum_{i=1}^{d_{ff}}\|W_{up}[i,:]\|_2$, and $\Omega_{Q}(\mathcal{W}_l) \triangleq \sum_{i=1}^{d_k\cdot h}\|W_{Q}[i,:]\|_2$.
\cref{tab:ablation_groups} compares the performance of the baseline model with ablations varying the order of magnitude of the hyperparameters $\alpha$ and $T$, and the group selection. First, {for a given sparsity level $s$,} the choice of groups in \cref{subsec:groups} {achieves} higher {sparsity (30\% vs 18\% for $s=0.3$) and} better {performance (77.4\% vs 75.6\% for $s=0.3$)}
compared to penalizing only the first layer. These results demonstrate the superiority of the choice of groups in \texttt{GASP}. Second, for the ablations varying the value of the hyperparameters $\alpha$ and $T$, note that nearly all configurations consistently achieve the target sparsity with negligible variations in Top-1 accuracy. These results demonstrate the robustness of \texttt{GASP} to hyperparameter selection across a wide range spanning several orders of magnitude.

\begin{table}
\vspace{-5mm}
  \caption{Ablation experiments comparing the choices of groups \eqref{eq:final_objective} and \eqref{eq:first_layer_objective}, and assessing the robustness of \texttt{GASP} to the value of the hyperparameters $\alpha$ and $T$.}
  \label{tab:ablation_groups}
  \centering
  \begin{tabular}{@{} l c c c c c c c@{}} 
    \toprule
    Model & \makecell{Choice of\\groups} & $\alpha$ & \makecell{$T$\\ (epochs)} & $s$  & \makecell{Group\\ sparsity} & \makecell{FLOPs\\speedup} & \makecell{Top-1 \\acc.} \\
    \midrule
    DeiT-Base & - & - & - & - & 0\% & 1.00$\times$ & 83.36\% \\
    \midrule
    \texttt{GASP} & First layer only \eqref{eq:first_layer_objective}& 0.01 & 10 & 0.3  & 18\% & 1.23$\times$ & 75.6\% \\
    \texttt{GASP} & First layer only \eqref{eq:first_layer_objective}& 0.01 & 10 & 0.5  & 20\% & 1.26$\times$ & 73.6\% \\
    \texttt{GASP} & First layer only \eqref{eq:first_layer_objective}& 0.01 & 10 & 0.7  & 22\% & 1.28$\times$ & 70.2\% \\
    \midrule
    \texttt{GASP} & Both layers \eqref{eq:final_objective}& 0.01 & 10 & 0.3 & 30\% & 1.44$\times$ & 77.1\% \\
    \texttt{GASP} & Both layers \eqref{eq:final_objective}& 0.01 & 10 & 0.5 & 50\% & 2.01$\times$ & 74.6\% \\
    \texttt{GASP} & Both layers \eqref{eq:final_objective}& 0.01 & 10 & 0.7  & 70\% & 3.40$\times$ & 65.9\% \\
    \midrule
    \texttt{GASP} & Both layers \eqref{eq:final_objective}& 0.001 & 10      & 0.3 & 24\% & 1.36$\times$ & 77.0\% \\
    \texttt{GASP} & Both layers \eqref{eq:final_objective}& 0.01 & 10   & 0.3 & 30\% & 1.44$\times$ & 77.1\% \\
    \texttt{GASP} & Both layers \eqref{eq:final_objective}& 0.1 & 10   & 0.3 & 30\% & 1.44$\times$ & 77.1\% \\
    \midrule
    \texttt{GASP} & Both layers \eqref{eq:final_objective}& 0.1 & 1   & 0.3 & 30\% & 1.44$\times$ & 77.3\% \\
    \texttt{GASP} & Both layers \eqref{eq:final_objective}& 0.1 & 10  & 0.3 & 30\% & 1.44$\times$ & 77.1\% \\
    \texttt{GASP} & Both layers \eqref{eq:final_objective}& 0.1 & 100 & 0.3 & 30\% & 1.44$\times$ & 77.1\% \\
    \midrule
    \texttt{GASP} & Both layers \eqref{eq:final_objective}& 0.01 & 100  & 0.3 & 26\% & 1.34$\times$ & 77.0\% \\
    \bottomrule
  \end{tabular}
  \vspace{-8mm}
\end{table}
\section{Conclusion and Future Work}\label{sec:conclusion}

We propose \texttt{GASP}, an effective method featuring a principled choice of pruning groups and a novel schedule for regularization throughout optimization, which promotes the exact sparsity level specified by the user. These innovations make \texttt{GASP} competitive with {SOTA heuristics }%
based on saliency scores{,  which require expensive hyperparameter tuning}. Moreover, we demonstrate the generality of \texttt{GASP} by pruning a wide variety of model families and sizes across diverse tasks and datasets. Through a series of ablation studies, we validate our design choices and verify the robustness of \texttt{GASP} to hyperparameter selection.
The principled formulation of \texttt{GASP} facilitates the {rigorous} study of its theoretical guarantees for sparse recovery, which we consider a {promising} direction for future work.
{
\section{Acknowledgments}
The authors acknowledge the support of the NSF under grant 2031985, the Simons Foundation under grant 814201, the ONR MURI Program under grant 503405-78051, and the University of Pennsylvania Startup Funds.}

\bibliographystyle{splncs04}
\bibliography{main}

\begin{thebibliography}{10}
\providecommand{\url}[1]{\texttt{#1}}
\providecommand{\urlprefix}{URL }
\providecommand{\doi}[1]{https://doi.org/#1}

\bibitem{alvarez2016learning}
Alvarez, J.M., Salzmann, M.: Learning the number of neurons in deep networks.
  Advances in Neural Information Processing Systems  \textbf{29} (2016)

\bibitem{aminabadi2022deepspeed}
Aminabadi, R.Y., Rajbhandari, S., Awan, A.A., Li, C., Li, D., Zheng, E.,
  Ruwase, O., Smith, S., Zhang, M., Rasley, J., et~al.: Deepspeed-inference:
  enabling efficient inference of transformer models at unprecedented scale.
  In: SC22: International Conference for High Performance Computing,
  Networking, Storage and Analysis. pp. 1--15 (2022)

\bibitem{Ansel_PyTorch_2_Faster_2024}
Ansel, J., Yang, E., He, H., Gimelshein, N., Jain, A., Voznesensky, M., Bao,
  B., Bell, P., Berard, D., Burovski, E., Chauhan, G., Chourdia, A., Constable,
  W., Desmaison, A., DeVito, Z., Ellison, E., Feng, W., Gong, J., Gschwind, M.,
  Hirsh, B., Huang, S., Kalambarkar, K., Kirsch, L., Lazos, M., Lezcano, M.,
  Liang, Y., Liang, J., Lu, Y., Luk, C., Maher, B., Pan, Y., Puhrsch, C., Reso,
  M., Saroufim, M., Siraichi, M.Y., Suk, H., Suo, M., Tillet, P., Wang, E.,
  Wang, X., Wen, W., Zhang, S., Zhao, X., Zhou, K., Zou, R., Mathews, A.,
  Chanan, G., Wu, P., Chintala, S.: {PyTorch 2: Faster Machine Learning Through
  Dynamic Python Bytecode Transformation and Graph Compilation}. In: 29th ACM
  International Conference on Architectural Support for Programming Languages
  and Operating Systems, Volume 2 (ASPLOS '24). ACM (Apr 2024).
  \doi{10.1145/3620665.3640366}

\bibitem{ashkboos2024slicegpt}
Ashkboos, S., Croci, M.L., Nascimento, M.G.d., Hoefler, T., Hensman, J.:
  Slicegpt: Compress large language models by deleting rows and columns. arXiv
  preprint arXiv:2401.15024  (2024)

\bibitem{bach2012optimization}
Bach, F., Jenatton, R., Mairal, J., Obozinski, G., et~al.: Optimization with
  sparsity-inducing penalties. Foundations and Trends{\textregistered} in
  Machine Learning  \textbf{4}(1),  1--106 (2012)

\bibitem{bisk2020piqa}
Bisk, Y., Zellers, R., Gao, J., Choi, Y., et~al.: Piqa: Reasoning about
  physical commonsense in natural language. In: Proceedings of the AAAI
  conference on artificial intelligence. vol.~34, pp. 7432--7439 (2020)

\bibitem{brown2020language}
Brown, T., Mann, B., Ryder, N., Subbiah, M., Kaplan, J., Dhariwal, P.,
  Neelakantan, A., Shyam, P., Sastry, G., Askell, A., et~al.: Language models
  are few-shot learners. Advances in Neural Information Processing Systems
  \textbf{33},  1877--1901 (2020)

\bibitem{chavan2022vision}
Chavan, A., Shen, Z., Liu, Z., Liu, Z., Cheng, K.T., Xing, E.P.: Vision
  transformer slimming: Multi-dimension searching in continuous optimization
  space. In: Proceedings of the IEEE/CVF Conference on Computer Vision and
  Pattern Recognition. pp. 4931--4941 (2022)

\bibitem{chen2021autoformer}
Chen, M., Peng, H., Fu, J., Ling, H.: Autoformer: Searching transformers for
  visual recognition. In: Proceedings of the IEEE/CVF international Conference
  on Computer Vision. pp. 12270--12280 (2021)

\bibitem{chen2021only}
Chen, T., Ji, B., Ding, T., Fang, B., Wang, G., Zhu, Z., Liang, L., Shi, Y.,
  Yi, S., Tu, X.: Only train once: A one-shot neural network training and
  pruning framework. NeurIPS  (2021)

\bibitem{chen2021chasing}
Chen, T., Cheng, Y., Gan, Z., Yuan, L., Zhang, L., Wang, Z.: Chasing sparsity
  in vision transformers: An end-to-end exploration. Advances in Neural
  Information Processing Systems  \textbf{34},  19974--19988 (2021)

\bibitem{clark2018think}
Clark, P., Cowhey, I., Etzioni, O., Khot, T., Sabharwal, A., Schoenick, C.,
  Tafjord, O.: Think you have solved question answering? try arc, the ai2
  reasoning challenge. arXiv preprint arXiv:1803.05457  (2018)

\bibitem{cottier2025risingcoststrainingfrontier}
Cottier, B., Rahman, R., Fattorini, L., Maslej, N., Besiroglu, T., Owen, D.:
  The rising costs of training frontier ai models (2025),
  \url{https://arxiv.org/abs/2405.21015}

\bibitem{dai2023an}
Dai, Y., Chen, T., Wang, G., Robinson, D.: An adaptive half-space projection
  method for stochastic optimization problems with group sparse regularization.
  Transactions on Machine Learning Research  (2023)

\bibitem{deleu2023structuredsparsityinducingadaptive}
Deleu, T., Bengio, Y.: Structured sparsity inducing adaptive optimizers for
  deep learning (2023), \url{https://arxiv.org/abs/2102.03869}

\bibitem{devlin2018bert}
Devlin, J., Chang, M.W., Lee, K., Toutanova, K.: Bert: Pre-training of deep
  bidirectional transformers for language understanding. arXiv preprint
  arXiv:1810.04805  (2018)

\bibitem{ding2019global}
Ding, X., Ding, G., Zhou, X., Guo, Y., Han, J., Liu, J.: Global sparse momentum
  sgd for pruning very deep neural networks. arXiv preprint arXiv:1909.12778
  (2019)

\bibitem{dosovitskiy2020image}
Dosovitskiy, A., Beyer, L., Kolesnikov, A., Weissenborn, D., Zhai, X.,
  Unterthiner, T., Dehghani, M., Minderer, M., Heigold, G., Gelly, S., et~al.:
  An image is worth 16x16 words: Transformers for image recognition at scale.
  In: International Conference on Learning Representations (2021)

\bibitem{10253886}
Everman, B., Villwock, T., Chen, D., Soto, N., Zhang, O., Zong, Z.: Evaluating
  the carbon impact of large language models at the inference stage. In: 2023
  IEEE International Performance, Computing, and Communications Conference
  (IPCCC). pp. 150--157 (2023)

\bibitem{fang2024isomorphic}
Fang, G., Ma, X., Mi, M.B., Wang, X.: Isomorphic pruning for vision models. In:
  European Conference on Computer Vision. pp. 232--250. Springer (2024)

\bibitem{fang2023depgraph}
Fang, G., Ma, X., Song, M., Mi, M.B., Wang, X.: Depgraph: Towards any
  structural pruning. In: Proceedings of the IEEE/CVF Conference on Computer
  Vision and Pattern Recognition. pp. 16091--16101 (2023)

\bibitem{gao2019vacl}
Gao, S., Liu, X., Chien, L.S., Zhang, W., Alvarez, J.M.: Vacl: Variance-aware
  cross-layer regularization for pruning deep residual networks. In: 2019
  IEEE/CVF International Conference on Computer Vision Workshop (ICCVW). pp.
  2980--2988 (2019)

\bibitem{hassibi1992second}
Hassibi, B., Stork, D.: Second order derivatives for network pruning: Optimal
  brain surgeon. Advances in Neural Information Processing Systems  \textbf{5}
  (1992)

\bibitem{he2016deep}
He, K., Zhang, X., Ren, S., Sun, J.: Deep residual learning for image
  recognition. In: Proceedings of the IEEE conference on Computer Vision and
  Pattern Recognition. pp. 770--778 (2016)

\bibitem{kaplan2020scaling}
Kaplan, J., McCandlish, S., Henighan, T., Brown, T.B., Chess, B., Child, R.,
  Gray, S., Radford, A., Wu, J., Amodei, D.: Scaling laws for neural language
  models. arXiv preprint arXiv:2001.08361  (2020)

\bibitem{kinfu2025transformers}
Kinfu, K.A., Vidal, R.: Transformers with joint tokens and local-global
  attention for efficient human pose estimation. IEEE Transactions on Pattern
  Analysis and Machine Intelligence  (2026)

\bibitem{kinfu2023efficient}
Kinfu, K.A., Vidal, R.: Efficient vision transformer for human pose estimation
  via patch selection. In: Proceedings of the British Machine Vision Conference
  (BMVC) (2023)

\bibitem{kingma2014adam}
Kingma, D.P., Ba, J.: Adam: A method for stochastic optimization. arXiv
  preprint arXiv:1412.6980  (2014)

\bibitem{lecun1989optimal}
LeCun, Y., Denker, J., Solla, S.: Optimal brain damage. Advances in Neural
  Information Processing Systems  \textbf{2} (1989)

\bibitem{lee2024vision}
Lee, S.I., Koo, K., Lee, J.H., Lee, G., Jeong, S., O, S., Kim, H.: Vision
  transformer models for mobile/edge devices: a survey. Multimedia Systems
  \textbf{30}(2), ~109 (2024)

\bibitem{lee2025tailored}
Lee, S., Jeon, Y., Lee, S., Kim, J.: Tailored channel pruning: Achieve targeted
  model complexity through adaptive sparsity regularization. IEEE Access
  \textbf{13},  12113--12126 (2025)

\bibitem{DBLP:conf/iclr/0022KDSG17}
Li, H., Kadav, A., Durdanovic, I., Samet, H., Graf, H.P.: Pruning filters for
  efficient convnets. In: ICLR (2017)

\bibitem{li2021tokenpose}
Li, Y., Zhang, S., Wang, Z., Yang, S., Yang, W., Xia, S.T., Zhou, E.:
  Tokenpose: Learning keypoint tokens for human pose estimation. In:
  Proceedings of the IEEE/CVF International Conference on Computer Vision. pp.
  11313--11322 (2021)

\bibitem{li2025prance}
Li, Y., Tang, C., Meng, Y., Fan, J., Chai, Z., Ma, X., Wang, Z., Zhu, W.:
  Prance: Joint token-optimization and structural channel-pruning for adaptive
  vit inference. IEEE Transactions on Pattern Analysis and Machine Intelligence
   (2025)

\bibitem{liang2022not}
Liang, Y., Ge, C., Tong, Z., Song, Y., Wang, J., Xie, P.: Not all patches are
  what you need: Expediting vision transformers via token reorganizations.
  arXiv preprint arXiv:2202.07800  (2022)

\bibitem{lin2014microsoft}
Lin, T.Y., Maire, M., Belongie, S., Hays, J., Perona, P., Ramanan, D.,
  Doll{\'a}r, P., Zitnick, C.L.: Microsoft coco: Common objects in context. In:
  European Conference on Computer Vision. pp. 740--755. Springer (2014)

\bibitem{liu2022adaptive}
Liu, X., Wu, T., Guo, G.: Adaptive sparse vit: Towards learnable adaptive token
  pruning by fully exploiting self-attention. arXiv preprint arXiv:2209.13802
  (2022)

\bibitem{liu2017learning}
Liu, Z., Li, J., Shen, Z., Huang, G., Yan, S., Zhang, C.: Learning efficient
  convolutional networks through network slimming. In: Proceedings of the IEEE
  international Conference on Computer Vision. pp. 2736--2744 (2017)

\bibitem{loshchilov2017decoupled}
Loshchilov, I., Hutter, F.: Decoupled weight decay regularization. arXiv
  preprint arXiv:1711.05101  (2017)

\bibitem{ma2022ppt}
Ma, H., Wang, Z., Chen, Y., Kong, D., Chen, L., Liu, X., Yan, X., Tang, H.,
  Xie, X.: Ppt: token-pruned pose transformer for monocular and multi-view
  human pose estimation. In: European Conference on Computer Vision. pp.
  424--442. Springer (2022)

\bibitem{ma2023llm}
Ma, X., Fang, G., Wang, X.: Llm-pruner: On the structural pruning of large
  language models. Advances in Neural Information Processing Systems
  \textbf{36},  21702--21720 (2023)

\bibitem{marcus1993building}
Marcus, M., Santorini, B., Marcinkiewicz, M.A.: Building a large annotated
  corpus of english: The penn treebank. Computational linguistics
  \textbf{19}(2),  313--330 (1993)

\bibitem{merity2016pointer}
Merity, S., Xiong, C., Bradbury, J., Socher, R.: Pointer sentinel mixture
  models. arXiv preprint arXiv:1609.07843  (2016)

\bibitem{molchanov2019importance}
Molchanov, P., Mallya, A., Tyree, S., Frosio, I., Kautz, J.: Importance
  estimation for neural network pruning. In: Proceedings of the IEEE/CVF
  Conference on Computer Vision and Pattern Recognition. pp. 11264--11272
  (2019)

\bibitem{moreau1962fonctions}
Moreau, J.J.: Fonctions convexes duales et points proximaux dans un espace
  hilbertien. Comptes rendus hebdomadaires des s{\'e}ances de l'Acad{\'e}mie
  des sciences  \textbf{255},  2897--2899 (1962)

\bibitem{papa2024survey}
Papa, L., Russo, P., Amerini, I., Zhou, L.: A survey on efficient vision
  transformers: algorithms, techniques, and performance benchmarking. IEEE
  Transactions on Pattern Analysis and Machine Intelligence  \textbf{46}(12),
  7682--7700 (2024)

\bibitem{raffel2020exploring}
Raffel, C., Shazeer, N., Roberts, A., Lee, K., Narang, S., Matena, M., Zhou,
  Y., Li, W., Liu, P.J.: Exploring the limits of transfer learning with a
  unified text-to-text transformer. Journal of Machine Learning Research
  \textbf{21}(140),  1--67 (2020)

\bibitem{rajpurkar2016squad100000questionsmachine}
Rajpurkar, P., Zhang, J., Lopyrev, K., Liang, P.: Squad: 100,000+ questions for
  machine comprehension of text (2016), \url{https://arxiv.org/abs/1606.05250}

\bibitem{rao2021dynamicvit}
Rao, Y., Zhao, W., Liu, B., Lu, J., Zhou, J., Hsieh, C.J.: Dynamicvit:
  Efficient vision transformers with dynamic token sparsification. Advances in
  Neural Information Processing Systems  \textbf{34},  13937--13949 (2021)

\bibitem{ILSVRC15}
Russakovsky, O., Deng, J., Su, H., Krause, J., Satheesh, S., Ma, S., Huang, Z.,
  Karpathy, A., Khosla, A., Bernstein, M., Berg, A.C., Fei-Fei, L.: {ImageNet
  Large Scale Visual Recognition Challenge}. International Journal of Computer
  Vision (IJCV)  \textbf{115}(3),  211--252 (2015).
  \doi{10.1007/s11263-015-0816-y}

\bibitem{sakaguchi2021winogrande}
Sakaguchi, K., Bras, R.L., Bhagavatula, C., Choi, Y.: Winogrande: An
  adversarial winograd schema challenge at scale. Communications of the ACM
  \textbf{64}(9),  99--106 (2021)

\bibitem{sengupta2025you}
Sengupta, A., Chaudhary, S., Chakraborty, T.: You only prune once: Designing
  calibration-free model compression with policy learning. In: The Thirteenth
  International Conference on Learning Representations (2025),
  \url{https://openreview.net/forum?id=5RZoYIT3u6}

\bibitem{ptflops}
Sovrasov, V.: ptflops: a flops counting tool for neural networks in pytorch
  framework (2018-2024),
  \url{https://github.com/sovrasov/flops-counter.pytorch}

\bibitem{alpaca}
Taori, R., Gulrajani, I., Zhang, T., Dubois, Y., Li, X., Guestrin, C., Liang,
  P., Hashimoto, T.B.: Stanford alpaca: An instruction-following llama model.
  \url{https://github.com/tatsu-lab/stanford_alpaca} (2023)

\bibitem{touvron2021training}
Touvron, H., Cord, M., Douze, M., Massa, F., Sablayrolles, A., J{\'e}gou, H.:
  Training data-efficient image transformers \& distillation through attention.
  In: International Conference on Machine Learning. pp. 10347--10357. PMLR
  (2021)

\bibitem{touvron2023llama}
Touvron, H., Martin, L., Stone, K., Albert, P., Almahairi, A., Babaei, Y.,
  Bashlykov, N., Batra, S., Bhargava, P., Bhosale, S., et~al.: Llama 2: Open
  foundation and fine-tuned chat models. arXiv preprint arXiv:2307.09288
  (2023)

\bibitem{vaswani2017attention}
Vaswani, A., Shazeer, N., Parmar, N., Uszkoreit, J., Jones, L., Gomez, A.N.,
  Kaiser, {\L}., Polosukhin, I.: Attention is all you need. Advances in Neural
  Information Processing Systems  \textbf{30} (2017)

\bibitem{wang2023trainability}
Wang, H., Fu, Y.: Trainability preserving neural pruning. In: The Eleventh
  International Conference on Learning Representations (2023),
  \url{https://openreview.net/forum?id=AZFvpnnewr}

\bibitem{wang2021neural}
Wang, H., Qin, C., Zhang, Y., Fu, Y.: Neural pruning via growing
  regularization. In: International Conference on Learning Representations
  (ICLR) (2021)

\bibitem{wen2016learning}
Wen, W., Wu, C., Wang, Y., Chen, Y., Li, H.: Learning structured sparsity in
  deep neural networks. Advances in Neural Information Processing Systems
  \textbf{29} (2016)

\bibitem{wolf2020huggingfacestransformersstateoftheartnatural}
Wolf, T., Debut, L., Sanh, V., Chaumond, J., Delangue, C., Moi, A., Cistac, P.,
  Rault, T., Louf, R., Funtowicz, M., Davison, J., Shleifer, S., von Platen,
  P., Ma, C., Jernite, Y., Plu, J., Xu, C., Scao, T.L., Gugger, S., Drame, M.,
  Lhoest, Q., Rush, A.M.: Huggingface's transformers: State-of-the-art natural
  language processing (2020), \url{https://arxiv.org/abs/1910.03771}

\bibitem{wu2024auto}
Wu, X., Gao, S., Zhang, Z., Li, Z., Bao, R., Zhang, Y., Wang, X., Huang, H.:
  Auto-train-once: Controller network guided automatic network pruning from
  scratch. In: Proceedings of the IEEE/CVF Conference on Computer Vision and
  Pattern Recognition. pp. 16163--16173 (2024)

\bibitem{xu2022vitpose}
Xu, Y., Zhang, J., Zhang, Q., Tao, D.: Vitpose: Simple vision transformer
  baselines for human pose estimation. Advances in Neural Information
  Processing Systems  \textbf{35},  38571--38584 (2022)

\bibitem{Yang_2023_CVPR}
Yang, H., Yin, H., Shen, M., Molchanov, P., Li, H., Kautz, J.: Global vision
  transformer pruning with hessian-aware saliency. In: CVPR (2023)

\bibitem{yang2019deephoyer}
Yang, H., Wen, W., Li, H.: Deephoyer: Learning sparser neural network with
  differentiable scale-invariant sparsity measures. arXiv preprint
  arXiv:1908.09979  (2019)

\bibitem{yuan2021hrformer}
Yuan, Y., Fu, R., Huang, L., Lin, W., Zhang, C., Chen, X., Wang, J.: Hrformer:
  High-resolution transformer for dense prediction. arXiv preprint
  arXiv:2110.09408  (2021)

\bibitem{zellers2019hellaswag}
Zellers, R., Holtzman, A., Bisk, Y., Farhadi, A., Choi, Y.: Hellaswag: Can a
  machine really finish your sentence? arXiv preprint arXiv:1905.07830  (2019)

\bibitem{zhang2022opt}
Zhang, S., Roller, S., Goyal, N., Artetxe, M., Chen, M., Chen, S., Dewan, C.,
  Diab, M., Li, X., Lin, X.V., et~al.: Opt: Open pre-trained transformer
  language models. arXiv preprint arXiv:2205.01068  (2022)

\bibitem{10.1145/3603618}
Zheng, C., Wu, W., Chen, C., Yang, T., Zhu, S., Shen, J., Kehtarnavaz, N.,
  Shah, M.: Deep learning-based human pose estimation: A survey. ACM Comput.
  Surv.  \textbf{56}(1) (Aug 2023). \doi{10.1145/3603618}

\end{thebibliography}

\clearpage
\setcounter{page}{1}
\appendix

\section{Experiments on ConvNets}\label{sec:conv_nets}
We demonstrate the generalization of \texttt{GASP} beyond the transformer architecture by extending it to ConvNets. Taking ResNet-34 \cite{he2016deep} as an illustrative example, the structure inside each residual block is \texttt{conv1-BN1-ReLU-conv2}. Our analysis in \cref{sec:methodology} extends to this architecture by realizing that each block's output is
\begin{equation}\label{eq:cnn_decomposition}
    Y = f(W_{\texttt{conv1}}, W_{\texttt{conv2}}, \gamma, \beta;X)  = \sum_{i=1}^h W_{\texttt{conv2}}[:, i] * \phi(\beta_i + (\gamma_i\, W_{\texttt{conv1}}[i, :] *\,X)),
\end{equation}
where $W_{\texttt{conv1}}[i,:]$ are parameters of the $i$-th output channel of \texttt{conv1}, $W_{\texttt{conv2}}[:,i]$ are the $i$-th input channel parameters across filters of \texttt{conv2}, $*$ is the convolution operator, $\phi$ is ReLU, $\beta$ and $\gamma$ are the Batch Normalization bias and scaling vectors, $h$ is the number of output channels in \texttt{conv1} and $X$ is the input. The pruning groups suggested by \eqref{eq:cnn_decomposition} correspond to output filters of \texttt{conv1}, together with the corresponding scaling and bias of the Batch Normalization and input filters of \texttt{conv2}. These pruning groups are used by saliency methods \cite{molchanov2019importance}, as explained in \cref{sec:related_work}. 

\begin{wraptable}{r}{.5\textwidth}\centering
    \vspace{-1.2cm}
    \caption{Experiment pruning ResNet-34 on ImageNet-1K. * not reported.}\label{tab:cnn}
    \begin{tabular}{lccc}
        \toprule
        Method & \makecell{Group \\ sparsity} & \makecell{FLOPs \\ speedup}  & 
        \makecell{Top-1\\ acc.}\\
        \midrule
        ResNet-34 & 0\% & 1.00$\times$ & 73.34\% \\
        \midrule
        Taylor-FO \cite{molchanov2019importance} & * & 1.29$\times$& 72.83\%\\
        GReg \cite{wang2021neural} &  * & 1.33$\times$ &  73.61\%\\
        TPP \cite{wang2023trainability} &  * & 1.33$\times$ &  73.77\%\\
        TCP \cite{lee2025tailored} & * & 1.33$\times$ &  73.79\%\\
        TCP \cite{lee2025tailored} & * & 1.33$\times$ &  73.73\%\\
        \midrule
        \texttt{GASP} ($s=0.20$) & 20.0\% & 1.33$\times$  & 73.60\%\\
        \texttt{GASP} ($s=0.25$) & 25.0\% & 1.40$\times$  & 73.40\%\\
        \texttt{GASP} ($s=0.30$) & 30.0\% & 1.48$\times$  & 73.37\%\\
        \bottomrule
    \end{tabular}
\end{wraptable}

\myparagraph{Implementation details} We pruned a pretrained ResNet-34 for image classification on ImageNet-1K using \texttt{GASP} for 120 epochs, the same experimental setting used in the SOTA method TCP \cite{lee2025tailored}. We used the Adam optimizer with batch size of 256, no weight decay, learning rate of $10^{-5}$ and cosine learning rate schedule with no warm-up. For the parameters of our method we used $\alpha$=$0.01$ and $T $=$1$ epoch. 

\myparagraph{Comparison with SOTA methods} \cref{tab:cnn} compares the performance of \texttt{GASP} with target sparsities 0.2, 0.25 and 0.3, against the uncompressed model, well-established methods \cite{molchanov2019importance, wang2021neural, wang2023trainability}, and the SOTA method, TCP \cite{lee2025tailored}. \texttt{GASP} maintains the accuracy of the uncompressed model and achieves comparable performance as the SOTA method, TCP. We attribute the gap in performance against TCP to their use of highly tuned training recipe for finetuning ResNet-34, whereas \texttt{GASP} uses the standard Adam optimizer across all domains, tasks, datasets and architectures. These strong results demonstrate the generality and robustness of \texttt{GASP} across architectures.

\section{Extended tables}\label{sec:throughput}

In this section we extend our results in all tables presented to include the absolute measurements of FLOPs and throughput, as well as the relative throughput improvement with respect to the uncompressed model. We avoid comparisons with other methods in terms of absolute FLOPs and throughput because most competitor methods do not provide code supporting their FLOPs calculations and use different hardware for throughput calculations, nor do they provide checkpoints to facilitate the evaluation of these quantities ourselves. For the image classification models we use the ptflops tool \cite{ptflops} for calculating FLOPs over a single input (batch size of 1) with dimensions $(3, 224, 224)$. For the Human Pose Estimation models we use MMPose to calculate FLOPs over a single input with dimensions $(3, 256, 192)$. For language models we use the DeepSpeed library \cite{aminabadi2022deepspeed} to calculate FLOPs over a single input with a sequence length of $1024$ tokens for Llama2 and OPT models and a sequence length of $384$ for BERT models. For all models we use the DeepSpeed library for the evaluation of throughput on a single NVIDIA A40 GPU (48 GB of GPU memory) with the same input dimensions as for the calculation of FLOPs but different batch sizes. We use a batch size of $256$ for vision models, a batch size of $32$ for LLama2 and OPT models and a batch size of $128$ for BERT models. We report the average throughput over $100$ mini-batches. The standard deviation in all cases is below 1\% of the mean so it is omitted for clarity.

\begin{table*}
  \caption{Extension of \cref{tab:bert}: Experiment pruning BERT on SQuADv1.1.}
  \centering
  \begin{tabular}{@{} l c c c c c@{}} 
    \toprule
    Method  & \makecell{Group\\ sparsity} & GFLOPs & \makecell{Throughput\\tokens/sec}  & \makecell{Exact \\match}  & \makecell{F1}\\
    \midrule
    BERT  & 0\% & 35.3 & 76949  & 81.0\%  & 88.3\% \\
    \midrule
    \texttt{GASP}$'$ ($\lambda$=$1$$\times$$10^{-5}$) & {4.6\%} &  33.8 (1.05$\times$) & 78418 (+ 2\%)  &78.6\% & 87.2\% \\
    \texttt{GASP}$'$ ($\lambda$=$5$$\times$$10^{-5}$) & {37.5\%} & 22.5 (1.60$\times$) & 97230 (+ 26\%) & 75.1\% & 84.7\% \\
    \texttt{GASP}$'$ ($\lambda$=$1$$\times$$10^{-4}$) & {76.8\%} & 8.9 (3.96$\times$) & 167475 (+ 118\%) & 68.8\% & 79.7\% \\
    \midrule
    \texttt{GASP} ($s=0.1$) & {10.0\%} &  32.0 (1.11$\times$) & 80327 (+ 4\%)& 78.0\% & 86.7\% \\
    \texttt{GASP} ($s=0.2$) & {20.0\%} &  28.4 (1.24$\times$) & 84830 (+ 10\%) & 77.0\% & 85.9\% \\
    \texttt{GASP} ($s=0.3$) & 30.0\% & 25.0 (1.41$\times$) & 89964 (+ 17\%)& 75.6\% & 85.1\% \\
    \bottomrule
  \end{tabular}
\end{table*}

\begin{table*}
  \caption{Extension of \cref{tab:llama}: Experiment pruning Llama2-7B. We report the average zero-shot accuracy over 5 reasoning tasks.}
\centering
  \begin{tabular}{@{} l c c c c c@{}} 
    \toprule
    Method & \makecell{Group\\ sparsity} & \makecell{TFLOPs} & \makecell{Throughput\\ (tokens/s)}  & \makecell{Avg. Zero-\\shot acc.} \\
    \midrule
    Llama2-7B & 0\% & 13.53 & 1301 & 69.0\% \\
    \midrule
    \texttt{GASP} ($s=0.5$)&  19.2\% & 11.37 (1.19$\times$) &  1485 (+14\%)& 65.3\% \\
    \texttt{GASP} ($s=0.7$)& 20.6\% & 11.20 (1.21$\times$) &  1499 (+15\%)& 64.9\% \\
    \texttt{GASP} ($s=0.9$)& 22.0\% & 11.03 (1.23$\times$) &  1519 (+17\%)& 64.2\% \\
    \bottomrule
  \end{tabular}
\end{table*}

\begin{table*}
  \caption{Extension of \cref{tab:opt}: Experiment pruning OPT models of sizes 125M to 6.7B on 4 different datasets: C4, Wikitext2, Alpaca and Penn Treebank. We report the average zero-shot accuracy over 5 reasoning tasks. We fixed the target sparsity to $s=0.1$.}
  \centering
  \begin{tabular}{@{} l c c c c c@{}} 
    \toprule
    Model & Dataset & \makecell{Group\\ sparsity} & \makecell{TFLOPs} & \makecell{Throughput\\ (tokens/s)}  & \makecell{Avg. Zero-\\shot acc.} \\
    \midrule
    OPT-125m & - & 0\% & 0.25 & 54972 & 41.0\% \\
    \texttt{GASP}& C4 & 4.3\% & 0.25 (1.03$\times$)& 57399 (+ 4\%) & 41.3\% \\
    \midrule
    OPT-1.3B & - & 0\% & 2.69 & 5915 & 50.6\% \\
    \texttt{GASP}& C4 & 7.1\% & 2.51 (1.07$\times$)& 6180 (+ 5\%) & 52.5\% \\
    \midrule
    OPT-2.7B & - & 0\% & 5.32& 2996 & 53.5\% \\
    \texttt{GASP}& C4 & 7.9\% & 5.01 (1.08$\times$)& 3281 (+ 9\%) & 56.1\% \\
    \midrule
    OPT-6.7B & - & 0\% & 13.62& 1246 & 57.7\% \\
    \texttt{GASP} & C4& 7.2\% & 12.67 (1.08$\times$)& 1289 (+ 4\%) & 58.0\%\\
    \texttt{GASP} & Wikitext-2 & 6.2\% & 12.80 (1.06$\times$)& 1300 (+ 4\%) & 60.3\% \\
    \texttt{GASP} & Alpaca & 7.5\% & 12.63 (1.08$\times$)& 1308 (+ 5\%) & 59.2\% \\
    \texttt{GASP} & Penn Treebank & 6.5\% & 12.76 (1.07$\times$)& 1308 (+ 5\%) & 56.5\% \\
    \bottomrule
  \end{tabular}
\end{table*}

\begin{table*}
  \caption{Extension of \cref{tab:coco}: Experiment pruning ViTPose-Base on COCO for human pose estimation. We vary the target sparsity $s$ in our method over 0.1, 0.2, and 0.3. }
  \centering
  \begin{tabular}{@{} l c c c c c@{}} 
    \toprule
    Method & \makecell{Group\\ sparsity} & GFLOPs  & \makecell{Throughput\\ (im/sec)}  & \makecell{AP} \\
    \midrule
    ViTPose-Base & 0\% & 17.86 & 155 & 75.7\% \\
    \midrule
    \texttt{GASP} ($s=0.1$) & 10.0\% & 16.57 (1.08$\times$) & 163 (+ 5\%) & 75.2\% \\
    \texttt{GASP} ($s=0.2$) & 20.0\% & 14.91 (1.20$\times$) & 168 (+ 9\%) & 75.0\% \\
    \texttt{GASP} ($s=0.3$)  & 30.0\% & 13.24 (1.35$\times$) & 183 (+ 18\%) & 74.8\%\\
    \bottomrule
  \end{tabular}
\end{table*}

\begin{table*}
  \caption{Extension of \cref{tab:imagenet}: Experiment pruning DeiT-Base with distillation on ImageNet-1K for image classification. We vary the target sparsity $s$ in our method over 0.3, 0.5, and 0.7.}
  \centering
  \begin{tabular}{@{} l c c c c@{}} 
    \toprule
    Method & \makecell{Group\\ sparsity} & GFLOPs  & \makecell{Throughput\\ (im/sec)}  & \makecell{Top-1 \\acc.}\\
    \midrule
    DeiT-Base & 0\% & 17.00  & 409  & 83.3\% \\
    \midrule
    \texttt{GASP} ($s=0.3$)  & 30.0\% & 11.89 (1.43$\times$) & 488 (+ 20\%) & 81.6\% \\
    \texttt{GASP} ($s=0.5$)  & 50.0\% & 8.5 (2.00$\times$) & 595 (+ 46\%) & 80.5\% \\
    \texttt{GASP} ($s=0.7$)  & 70.0\% & 5.15 (3.29$\times$) & 743 (+ 82\%) & 76.8\% \\
    \bottomrule
  \end{tabular}
\end{table*}

\begin{table*}
  \caption{Extension of \cref{tab:ablation_groups}: Ablation experiments comparing the choices of groups \eqref{eq:final_objective} and \eqref{eq:first_layer_objective}, and assessing the robustness of \texttt{GASP} to the value of the hyperparameters $\alpha$ and $T$.}
  \centering
  \begin{tabular}{@{} l c c c c c c c c@{}} 
    \toprule
    \makecell{Choice of\\groups} & $\alpha$ & \makecell{$T$\\ (epochs)} & $s$  & \makecell{Group\\ sparsity} & GFLOPs & \makecell{Throughput\\(im/sec)} & \makecell{Top-1 \\acc.} \\
    \midrule
    \multicolumn{4}{l}{DeiT-Base} & 0\% & 17.00  & 409 & 83.36\% \\
    \midrule
    First layer only \eqref{eq:first_layer_objective}& 0.01 & 10 & 0.3  & 18\% & 13.63 (1.23$\times$) & 472 (+ 15\%) & 75.6\% \\
    First layer only \eqref{eq:first_layer_objective}& 0.01 & 10 & 0.5  & 20\% & 13.25 (1.26$\times$) & 474 (+ 16\%) & 73.6\% \\
    First layer only \eqref{eq:first_layer_objective}& 0.01 & 10 & 0.7  & 22\% & 12.90 (1.28$\times$) & 485 (+ 19\%) & 70.2\% \\
    \midrule
    Both layers \eqref{eq:final_objective}& 0.01 & 10 & 0.3 & 30\% & 11.75 (1.44$\times$) & 516 (+ 26\%) & 77.1\% \\
    Both layers \eqref{eq:final_objective}& 0.01 & 10 & 0.5 & 50\% & 8.40 (2.01$\times$) & 652 (+ 60\%) & 74.6\% \\
    Both layers \eqref{eq:final_objective}& 0.01 & 10 & 0.7  & 70\% &4.99 (3.40$\times$) & 904 (+ 121\%) & 65.9\% \\
    \midrule
    Both layers \eqref{eq:final_objective}& 0.001 & 10      & 0.3 & 24\% & 12.50 (1.36$\times$) & 488 (+ 20\%) & 77.0\% \\
    Both layers \eqref{eq:final_objective}& 0.01 & 10   & 0.3 & 30\% & 11.75 (1.44$\times$) & 516  (+ 26\%) & 77.1\% \\
    Both layers \eqref{eq:final_objective}& 0.1 & 10   & 0.3 & 30\% & 11.75 (1.44$\times$) & 519 (+ 27\%) & 77.1\% \\
    \midrule
    Both layers \eqref{eq:final_objective}& 0.1 & 1   & 0.3 & 30\% & 11.79 (1.44$\times$) & 503 (+ 23\%) & 77.3\% \\
    Both layers \eqref{eq:final_objective}& 0.1 & 10  & 0.3 & 30\% &  11.75 (1.44$\times$) & 519 (+ 27\%) & 77.1\% \\
    Both layers \eqref{eq:final_objective}& 0.1 & 100 & 0.3 & 30\% & 11.75 (1.44$\times$) & 516 (+ 26\%) & 77.1\% \\
    \midrule
    Both layers \eqref{eq:final_objective}& 0.01 & 100  & 0.3 & 26\% & 11.78 (1.34$\times$) & 512 (+ 25\%) & 77.0\% \\
    \bottomrule
  \end{tabular}
\end{table*}

\begin{table*}
    \centering
    \caption{Extension of \cref{tab:cnn}: Experiment pruning ResNet-34 on ImageNet-1K}
    \begin{tabular}{lcccc}
        \toprule
        Method & \makecell{Group \\ sparsity} & GFLOPs  &\makecell{Throughput\\(im/sec)} &  
        \makecell{Top-1\\ acc.}\\
        \midrule
        ResNet-34 & 0\% & 4.08 & 1289  & 73.34\% \\
        \midrule
        \texttt{GASP} ($s=0.20$) & 20.0\% & 3.07 (1.33$\times$) & 2535 (+ 95\%)  & 73.60\%\\
        \texttt{GASP} ($s=0.25$) & 25.0\% & 2.93 (1.40$\times$) & 2545 (+ 96\%) & 73.40\%\\
        \texttt{GASP} ($s=0.30$) & 30.0\% & 2.77 (1.48$\times$) & 2630 (+ 102\%) & 73.37\%\\
        \bottomrule
    \end{tabular}
\end{table*}

\end{document}